\documentclass{ceurart}
\usepackage{graphicx}
\usepackage{listings}
\begin{document}
\conference{}
\copyrightclause{}
\conference{}




\title{Axiom@mReDDIT2026: A Cost-Sensitive Learning Approach to Multilingual Regret Detection and Domain Identification}

\author[1]{Md. Ajwad Hossain}[%
    email=md.ajwadhossain@gmail.com, 
    url=https://github.com/Ajwad07
]
\address[1]{Chittagong University of Engineering \& Technology (CUET), Chattogram, Bangladesh}
\maketitle


\begin{abstract}
  This paper describes the Axiom team's system submission for Task 3 - mReDDIT at the HASOC 2026 shared task. We model the problem as two decoupled sequence classification tasks utilizing language-specific foundational encoders: XLM-RoBERTa for English and MuRIL for Tulu. To address the severe class imbalance inherent in the dataset, where instances of ``No Regret'' heavily outnumber ``Action'' and ``Inaction'', we introduce a cost-sensitive learning approach via a dynamically weighted Cross-Entropy loss function. Furthermore, we concatenate post titles with body texts to maximize contextual signals within our sequence windows. Our proposed methodology achieved highly competitive results, securing a 3rd place overall finish on the English track with a Regret Macro F1 of 0.8335, alongside a 7th place overall finish on the Tulu track (Regret Macro F1: 0.5591). Finally, we provide a token-level error analysis to highlight the linguistic boundaries where the model struggles to differentiate between high-arousal negative emotion and actual regret. Code is available on \href{https://github.com/Ajwad07/mReddit2026_Axiom}{GitHub}.
\end{abstract}



\section{Introduction}
Regret is a high-arousal negative emotion stemming from remorse or disappointment over past decisions. In the realm of affective computing and natural language processing (NLP), identifying regret requires parsing temporal dynamics, causality, and subtle linguistic cues extending significantly beyond foundational sentiment analysis \cite{balouchzahi2023reddit}. As social media platforms become vast repositories of code-mixed and multilingual user-generated content, there is a growing need for robust models capable of categorizing these nuanced affective states across diverse linguistic environments \cite{Sreelakshmi2024Detection, Siddique2025BERT-Enhanced}. 

The broader Hate Speech and Offensive Content Identification (HASOC) track \cite{hasoc_2025_overview_acm, hasoc_2026_overview_acm, hasoc_2026_overview_ceur} provides a critical environment for advancing affective computing. Specifically, Task 3 of the track, mReDDIT \cite{mreddit_2026_overview_acm, mreddit_2026_overview_ceur}, serves as a rigorous benchmark for evaluating regret detection and domain identification across both high-resource (English) and low-resource (Tulu, Kannada) languages. However, modeling social media text for this task presents two primary architectural bottlenecks. First, the data exhibits severe class imbalance, wherein non-regretful expressions heavily outweigh explicit expressions of action or inaction. Second, generalized multilingual models frequently struggle with representation limits in low-resource settings \cite{Khanuja2021MuRIL:}. While large generative language models offer extensive reasoning capabilities, their inference latency and structural instability often render them suboptimal for structured, sentence-level classification tasks.

To address these limitations, this paper presents a decoupled, dual-architecture classification pipeline developed by the Axiom team. The proposed system leverages fine-tuned, encoder-only architectures specifically \texttt{xlm-roberta-base} and \texttt{muril-base-cased} tailored to the specific typological needs of the English and Tulu tracks. To systematically mitigate the bias toward the majority class, the pipeline integrates a cost-sensitive learning framework utilizing dynamically weighted cross-entropy loss. Furthermore, the approach maximizes contextual disambiguation between general negative emotion and explicit regret by concatenating hierarchical text inputs (title and body) into extended context windows. 

This methodology yielded highly competitive performance, securing a 3rd place overall finish on the English leaderboard (0.8335 Regret Macro F1) and a 7th place finish on the Tulu leaderboard. The remainder of this paper is structured as follows: Section 2 details the proposed methodology and cost-sensitive formulation. Section 3 presents the official evaluation results. Section 4 provides a targeted linguistic error analysis of the English track to identify current model limitations, and Section 5 concludes with directions for future work.

\section{Related Work}

\subsection{Regret Detection \& Affective Computing}
Early computational approaches to regret detection relied on traditional machine learning architectures. The authors of the foundational ReDDIT dataset demonstrated that CNNs and BiLSTMs paired with static word embeddings provided an effective baseline \cite{balouchzahi2023reddit}. However, as affective computing on social media has evolved, tasks requiring the extraction of temporal dynamics and hypothetical inactions have increasingly shifted toward transformer-based architectures. Social media NLP tasks such as hate speech detection, threatening content identification, and sentiment analysis share deep methodological infrastructure with regret detection \cite{Sreelakshmi2024Detection, Rehan2023Fine-Tuning, Siddique2025BERT-Enhanced}. Specifically, both domains must computationally differentiate high-arousal negative emotions and mitigate the severe class imbalance inherent in real-world user-generated content, making their architectural solutions directly translatable to our regret detection pipeline.


\subsection{Cost-Sensitive Learning for Class Imbalance}
A primary challenge in social media text classification is severe class imbalance, which introduces majority-class bias into standard transformer classifiers \cite{Wais2025Learning}. To counteract this, cost-sensitive learning assigns higher classification weights to minority classes \cite{Ganganwar2023Employing}. Recent studies have shown that replacing standard loss with weighted cross-entropy functions refines model sensitivity, yielding notable F1-score improvements in multilingual text classification using BERT-based architectures \cite{Siddique2025BERT-Enhanced, Mahim2026Context-Aware}. While alternative methods such as focal loss have been adapted from computer vision, they do not universally outperform weighted cross-entropy on highly imbalanced text datasets \cite{Minkova2023Low-Resource}. Consequently, standard binary cross-entropy paired with calculated class weights remains a highly effective, computationally efficient mechanism for imbalance handling \cite{Wais2025Learning}, directly informing our approach to the mReDDIT dataset.

\subsection{MuRIL and Low-Resource Indian Language NLP}
Cross-lingual transfer learning enables effective NLP for low-resource languages by leveraging knowledge from high-resource language spaces \cite{A.2024Sentiment, Choenni2023Cross-Lingual}. However, generalized multilingual models frequently underperform on Indian languages because broad pre-training across over 100 languages leaves specific dialects with insufficient vocabulary representation \cite{Khanuja2021MuRIL:}. To address this limitation for the Tulu track, we utilize MuRIL (Multilingual Representations for Indian Languages). Trained exclusively on Indian language corpora and augmented with translated and transliterated document pairs, MuRIL provides superior cross-lingual signals \cite{Khanuja2021MuRIL:}. Previous literature confirms that MuRIL consistently outperforms generic multilingual transformers on Dravidian code-mixed datasets \cite{Sreelakshmi2024Detection} and achieves robust results when fine-tuned for specialized text classification tasks in Indic languages \cite{Pathak2022µBoost:, Bala2023AbhiPaw@}.

\section{Methodology}
\begin{figure*}[h]
    \centering
    \includegraphics[width=0.85\textwidth]{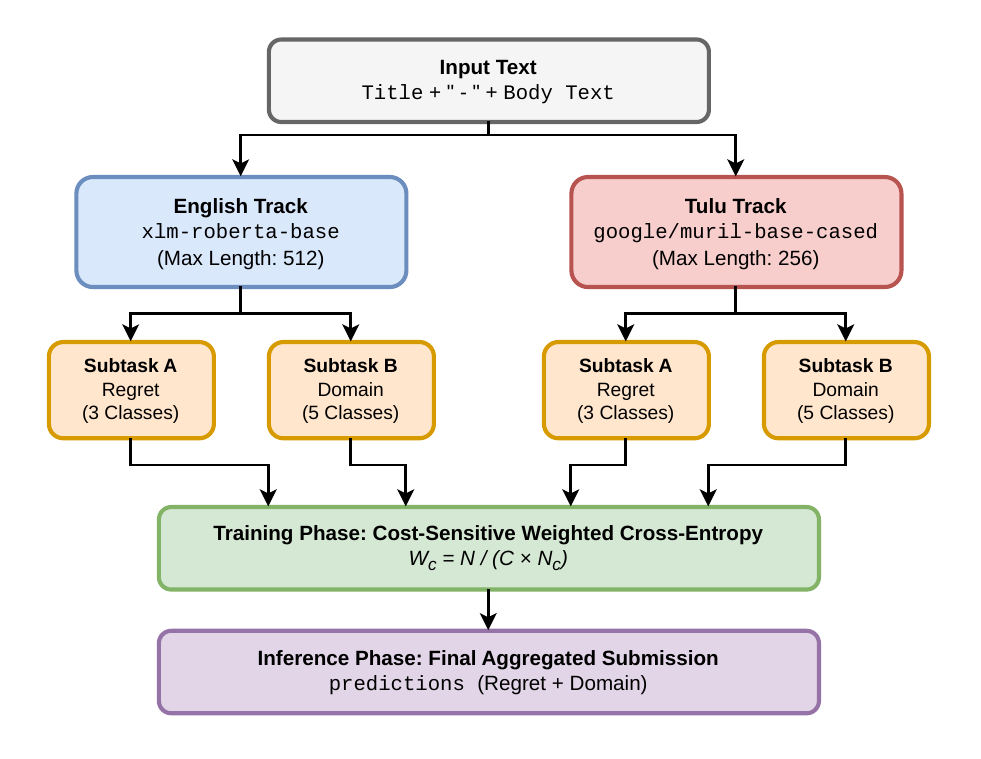}
    \caption{Architectural overview of the Axiom pipeline. The system decouples the mReDDIT shared task into two independent tracks with language-specific encoders. Each encoder branches into single-task classification heads, which are optimized using dynamically weighted Cross-Entropy before final aggregated inference.}
    \label{fig:architecture}
\end{figure*}
To effectively model regret detection and domain identification, we transition away from generative Large Language Models (which suffer from parsing errors and generation latency) toward a fine-tuned, encoder-only Transformer architecture. Our pipeline is designed to address two primary challenges observed in the mReDDIT dataset: contextual fragmentation and severe class imbalance.

\subsection{Input Representation \& Preprocessing}
Aggressive preprocessing techniques, such as stopword removal and stemming, frequently destroy the syntactic nuances required to differentiate between actions and inactions. Therefore, we adopted a ``light-touch'' cleaning approach. We utilized regular expressions to remove structural noise, specifically HTML tags and URLs, but preserved all punctuation, capitalization, and stopwords. 

Furthermore, to maximize the available contextual signal, we concatenated the \texttt{Title} and \texttt{Text} fields into a single input string separated by a hyphen (e.g., \texttt{Title - Text}). This concatenated string was tokenized using a maximum sequence length of 512 tokens to prevent the truncation of longer Reddit confessions.

\subsection{Task Decoupling (Subtask A \& Subtask B)}
The mReDDIT shared task requires predictions for both Regret Detection (Subtask A) and Domain Identification (Subtask B). Rather than utilizing a single model with a multi-task learning head which often suffers from gradient interference between competing objectives (e.g., highly imbalanced regret labels versus broader domain categories) we treated the shared task as two independent classification problems. While future work will formally benchmark this against a shared multi-task architecture, task decoupling allowed us to strictly isolate and optimize the training dynamics for each objective. 

For both the English and Tulu tracks, we trained two completely separate models:
\begin{itemize}
    \item \textbf{Subtask A (Regret Detection):} A 3-way classifier optimized exclusively for identifying Action, Inaction, and No Regret.
    \item \textbf{Subtask B (Domain Identification):} A 5-way classifier optimized exclusively for categorizing the domain of the post.
\end{itemize}

To best capture the linguistic nuances of each track, we utilized different foundational encoders. For the English track, we selected \texttt{xlm-roberta-base} due to its robust contextual representations across high-resource languages. For the Tulu track, we strategically switched the foundational encoder to \texttt{google/muril-base-cased} (MuRIL). While general multilingual models frequently suffer from representation limits in low-resource settings, MuRIL is exclusively pre-trained on Indian language corpora, providing superior subword tokenization and semantic alignment for Dravidian languages like Tulu without requiring comparative ablation.



\subsection{Cost-Sensitive Learning for Class Imbalance}
The core differentiator of our pipeline is our approach to the severe class imbalance in the training data, where the ``No Regret'' class heavily dominates the ``Action'' and ``Inaction'' classes. Standard unweighted Cross-Entropy loss frequently causes models to collapse into predicting the majority class to minimize overall loss. 

Therefore, rather than conducting an exhaustive ablation with standard cross-entropy, we directly integrated a custom, cost-sensitive loss function, as prior literature extensively demonstrates its necessity for highly skewed affective datasets. We computed balanced class weights across the training distribution using the formulation: 
$W_c = \frac{N}{C \times N_c}$
where $N$ is the total number of samples, $C$ is the number of classes, and $N_c$ is the number of samples in class $c$. This resulting weight tensor was passed directly into a PyTorch \texttt{CrossEntropyLoss} function, mathematically forcing the model to incur a much higher penalty for misclassifying the minority ``Action'' and ``Inaction'' classes.

\subsection{Training Setup}
To optimize GPU memory while preserving necessary context, we tailored our hyperparameters to the specific requirements of each language track. The complete training configurations are detailed in Table~\ref{tab:hyperparameters}. 

\begin{table}[h]
  \caption{Model Architecture and Training Hyperparameters per Track}
  \label{tab:hyperparameters}
  \centering
  \begin{tabular}{lcc}
    \toprule
    \textbf{Configuration / Hyperparameter} & \textbf{English Track} & \textbf{Tulu Track} \\
    \midrule
    Foundational Encoder & \texttt{xlm-roberta-base} & \texttt{muril-base-cased} \\
    Max Sequence Length & 512 & 256 \\
    Training Epochs & 15 & 20 \\
    Effective Batch Size (with Grad. Accum.) & 8 & 8 \\
    Learning Rate & 2e-5 & 2e-5 \\
    Warmup Period (Epochs) & 1.5 & 1.5 \\
    Weight Decay & 0.01 & 0.01 \\
    Best Model Selection Metric & \texttt{macro\_f1} & \texttt{macro\_f1} \\
    \bottomrule
  \end{tabular}
\end{table}

Critically, for both tracks, we explicitly configured the trainer to evaluate and restore checkpoints based strictly on the \texttt{macro\_f1} metric rather than validation loss. This ensured our final models were perfectly aligned with the competition's primary evaluation criteria.

\section{Results}

Our proposed system was evaluated on the official mReDDIT 2026 test sets for both the English and Tulu tracks. The final performance metrics for our submissions are summarized in Table~\ref{tab:results}.

\begin{table}[h]
  \caption{AXiom Team Performance across English and Tulu Tracks}
  \label{tab:results}
  \centering
  \begin{tabular}{llccc}
    \toprule
    \textbf{Track} & \textbf{Task} & \textbf{Accuracy} & \textbf{Macro F1} & \textbf{Weighted F1} \\
    \midrule
    \multirow{2}{*}{English} & Regret Detection & 0.8346 & \textbf{0.8335} & 0.8341 \\
    & Domain Identification & 0.8852 & \textbf{0.7646} & 0.8845 \\
    \midrule
    \multirow{2}{*}{Tulu} & Regret Detection & 0.6336 & \textbf{0.5591} & 0.6278 \\
    & Domain Identification & 0.7737 & \textbf{0.5430} & 0.7689 \\
    \bottomrule
  \end{tabular}
\end{table}

On the English track, our pipeline secured a 3rd place overall finish. Notably, our Regret Detection Macro F1 score of 0.8335 was the second-highest score achieved by any team in the competition for that specific subtask. This demonstrates that our cost-sensitive learning approach successfully mitigated the class imbalance issue that frequently degrades the performance of standard classifiers.


On the Tulu track, our MuRIL-based approach achieved a 7th place overall finish with a Regret Macro F1 of 0.5591 and an Overall Macro F1 of 0.5518. The performance gap between the English and Tulu tracks highlights the inherent challenges of modeling complex emotional boundaries in low-resource languages. This discrepancy is largely attributable to the severe scarcity of high-quality, diverse training samples for the minority ``Action'' and ``Inaction'' classes in Tulu, compounded by the morphological complexity of the language compared to English.

\section{Error Analysis \& Interpretability}


To better understand the limitations of our classification pipeline, we performed a targeted linguistic evaluation. Due to the absence of native Tulu speakers within our team, a granular token-level error analysis for the low-resource track was not feasible. Therefore, this error analysis focuses exclusively on the English track predictions generated by our XLM-RoBERTa model, as the language allows for a highly doable investigation into semantic boundaries. By extracting token-level attribution scores for the 61 misclassified instances in our validation set (out of 292 total samples), our analysis revealed three distinct failure modes:

\begin{itemize}
    \item \textbf{Negative Emotion Overlap (False Positives for Action):} The model frequently struggles to distinguish between general distress and actual regretful actions. In instances where the true label was \textit{No Regret} but the model predicted \textit{Action}, positive attribution scores clustered heavily around high-arousal negative tokens. For example, in a post titled \textit{``I Hate Being Alive and I'm Tired of Life,''} the model incorrectly predicted \textit{Action}. The attribution extraction revealed that the model was pushed toward this incorrect prediction by isolated tokens such as \texttt{end} (+0.232), \texttt{put} (+0.189), and \texttt{fear} (+0.174). The model conflated the description of severe emotional distress with the commission of a regretful act.
    
    \item \textbf{Syntactic Masking \& Fragmented Tokens (False Negatives for Action):} When an author describes an action using unusual phrasing or when tokenization fragments key verbs, the model often defaults to \textit{No Regret}. In a clear \textit{Action} instance containing the phrase \textit{``I didn't mean to lose my virginity,''} the model predicted \textit{No Regret}. Token analysis showed that the fragmented token \texttt{los} (+0.925) overwhelmingly biased the model toward the incorrect class, while the core contextual token \texttt{virgin} (-0.118) was entirely suppressed. 
    
    \item \textbf{The Action/Inaction Boundary Blur:} Distinguishing between what was done and what was \textit{not} done remains a significant challenge. In samples where the true label was \textit{Inaction} but the model predicted \textit{Action} (e.g., a post beginning with \textit{``Confused - Ive fallen for a girl at work, we hit it off''}), the model was heavily influenced by hypothetical tokens like \texttt{possible} (+0.301). The model interpreted the discussion of ``hitting it off'' and ``what was possible'' as concrete actions taking place, failing to recognize that the overarching narrative was expressing remorse over an unfulfilled romantic opportunity.
\end{itemize}

\section{Conclusion}
In this paper, we presented Team Axiom's methodology for the mReDDIT 2026 shared task. By decoupling the Regret Detection and Domain Identification tasks and employing language-specific encoders \texttt{xlm-roberta-base} for English and \texttt{muril-base-cased} for Tulu, we constructed a robust classification pipeline tailored to the typological demands of each track. Our central contribution, a dynamically weighted cost-sensitive learning framework, effectively mitigated the severe class imbalance inherent in social media regret datasets. This approach prevented the model from collapsing into majority-class predictions, leading to highly competitive performance, including a 3rd place overall finish on the English track with a Regret Macro F1 of 0.8335.

Despite these successes, our token-level error analysis revealed that transformer-based encoders still struggle to disentangle general high-arousal negative emotions from explicit regret, particularly when authors employ passive phrasing or hypothetical conditionals to describe inaction. Future work will explore integrating dependency parsing to explicitly map the causal relationships between subjects and action-oriented verbs. Additionally, leveraging advanced cross-lingual data augmentation techniques could further bridge the performance gap observed in low-resource Indian languages like Tulu, ensuring more equitable affective computing performance across diverse linguistic domains.

\begin{acknowledgments}
  The author would like to thank the organizers for providing this opportunity to contribute and take part in the shared task.
\end{acknowledgments}




\bibliography{refs}

\end{document}